\documentclass[letterpaper, 10pt, conference]{ieeeconf}
\IEEEoverridecommandlockouts
\usepackage{cite}
\usepackage{amsmath,amssymb,amsfonts}
\usepackage{graphicx}
\usepackage{xcolor}
\usepackage{booktabs}
\usepackage{multirow}
\usepackage{array}
\usepackage{soul}
\usepackage[hidelinks]{hyperref}

\newcommand{\draftmode}{0}
\ifnum\draftmode=1
  \newcommand{\todo}[1]{\textcolor{red}{\textbf{[TODO: #1]}}}
  \newcommand{\note}[1]{\textcolor{blue}{\textit{[#1]}}}
  \newcommand{\jg}[1]{\textcolor{teal}{\textbf{[JG: #1]}}}
  \newcommand{\shuran}[1]{\textcolor{purple}{\textbf{[SS: #1]}}}
\else
  \newcommand{\todo}[1]{}
  \newcommand{\note}[1]{}
  \newcommand{\jg}[1]{}
  \newcommand{\shuran}[1]{}
\fi

\usepackage{tikz}
\definecolor{findingbg}{HTML}{EEF2F7}
\definecolor{findingrule}{HTML}{5B6472}
\newcommand{\finding}[1]{%
  \par\vspace{0.5em}\noindent
  \begin{tikzpicture}
    \node[draw=findingrule, line width=0.5pt, fill=findingbg,
          rounded corners=3pt, inner xsep=7pt, inner ysep=5pt,
          text width=\dimexpr\columnwidth-14pt-1pt\relax, align=justify]
      (box) {\textcolor{findingrule}{\textbf{Finding(s):}}\ \textit{#1}};
    \fill[findingrule] ([xshift=0.25pt]box.north west) -- ([xshift=3pt]box.north west)
      -- ([xshift=3pt]box.south west) -- ([xshift=0.25pt]box.south west) -- cycle;
  \end{tikzpicture}%
  \par\vspace{0.5em}}

\newcommand{\src}{\mathrm{s}}
\newcommand{\tgt}{\mathrm{t}}

\begin{document}
\raggedbottom
\title{Hide, Erase, or Replace?\\
An Empirical Study of Cross-Gripper Policy Transfer}

\author{Jack Goler, Austin Patel, Chuer Pan, and Shuran Song%
\thanks{All authors are with Stanford University, Stanford, CA, USA.} \\
{\normalsize\tt \href{https://umi2umi.github.io}{umi2umi.github.io}}
}

\IEEEaftertitletext{%
  \vspace{-0.6em}
  \centering
  \refstepcounter{figure}\label{fig:teaser}%
  \includegraphics[width=\textwidth]{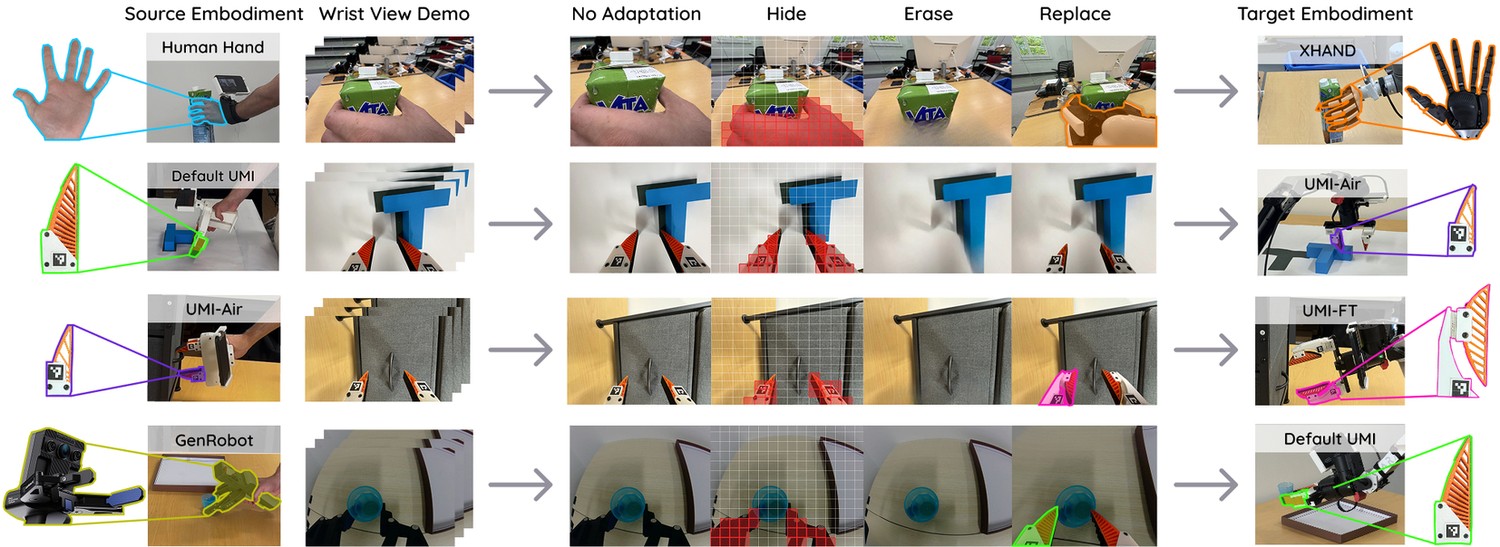}\\[0.35em]
  \parbox{\textwidth}{\footnotesize\textbf{Fig.~\thefigure.\quad Cross-Gripper Policy Transfer.} We studied four methods for wrist-view embodiment transfer: \emph{No adaptation} leaves the source
  end-effector in place. \emph{Hide} drops the vision tokens it covers. \emph{Erase}
  removes the end-effector and inpaints the background.
  \emph{Replace} re-renders the region as the target gripper. The resulting dataset
  is used, optionally with a few demonstrations on the target embodiment, to train a policy
  deployed on the target hardware (right). We compare all four under matched
  conditions and find that leaving the source data intact (\textit{no adaptation}) yields the best gripper transfer.}\\[0.6em]}

\maketitle

\begin{abstract}
Policies trained on wrist-camera observations are coupled to the gripper that
collected them and degrade when deployed on another gripper. Proposed remedies hide the end-effector out of the model's attention, erase it from the image, or
replace it with the target gripper. Prior works proposing these remedies find narrow cases where they shine. What is missing is a comprehensive evaluation across manipulation domains, diverse embodiments, and gripper transfer methodologies. We thus conduct an empirical study to compare three representative gripper transfer approaches against the unmodified-data control
under matched conditions on six manipulation experiments. These experiments span prehensile and non-prehensile contact modes, manipulation domains beyond pick-and-place, and conflicting embodiment-specific manipulation strategies. We also study differing embodiments: grippers with varying finger geometry in the UMI family, human hand to dexterous hand, and varied gripper cameras. Surprisingly, unmodified source data consistently matched or outperformed other strategies under both zero-shot and finetuning conditions. Gripper transfer methods that edit the source data end up destroying fine-grained contact details or introduce artifacts that outweigh the benefits of narrowing the visual gap. Datasets
collected on the wrong end-effector improve performance and are a pretraining resource rather
than a liability, but current visual adaptation methods cost more than they return.
\end{abstract}

\section{Introduction}

Handheld interfaces such as
UMI~\cite{chi2024umi} have made demonstration collection largely robot-agnostic: because the camera is mounted on the end-effector, the observations and actions depend on neither the robot's kinematics nor visual appearance. Eye-in-hand observations also generalize better than third-person ones, precisely because the view is anchored to the end-effector and keeps the task-relevant region fixed in the image~\cite{hsu2022visionbased}. What remains embodiment-specific is the end-effector itself. Thus when the end-effector is exchanged, the observation distribution shifts precisely where the policy has learned to attend, degrading performance. The problem is common: end-effector designs are revised, UMI exists in several variants~\cite{choi2026inthewildcompliantmanipulationumift,gupta2025umi, zhaxizhuoma2025fastumi}, and public datasets are collected on hardware that downstream users rarely possess. Because demonstrations are costly to obtain, re-collecting datasets per gripper is not practical.

Several remedies have been proposed, and they differ in what they do with the
end-effector pixels (Fig.~\ref{fig:teaser}). Cloak~\cite{piseno2026cloak} \emph{hides} them, dropping
the corresponding vision tokens from attention. Generative removal \emph{erases} them, inpainting
the background as though no end-effector were present. Replacement
methods~\cite{xu2025dexumi, chen2024mirage} \emph{replace} them, repainting one embodiment as another. They also differ in
cost: hiding only requires dropping gripper visual tokens at inference time, erasure and replacement
require segmentation and inpainting on the source dataset, and replacement requires a model of the embodiment being swapped to.
Each encodes a different assumption about how to treat the object-finger contact region: hiding and erasing assume it is dispensable, replacing assumes that matching the target end-effector's appearance matters more than preserving contact, and leaving data unmodified assumes the policy can tolerate the visual mismatch.

Existing works introduce manipulation tasks where their cross-gripper methods outperform existing practices, but the space lacks an empirical evaluation across manipulation domains under matched conditions. \textbf{Whether the more complex strategies broadly improve transferability has not been established; thus, a practitioner with a dataset on one end-effector
and a robot with another has little basis for choosing.}

This paper conducts this empirical study. We implement three representative strategies for
the cross-gripper transfer setting and evaluate them, together with the
unmodified-data control, while holding everything else fixed: only the
wrist-view image transformation varies. Each strategy is
evaluated on the target end-effector zero-shot and after finetuning on 25
target demonstrations. Additionally, we train a policy on a large set of target demonstrations to gauge the target end-effector's upper bound on the task. We also train a policy on 25 target demonstrations from scratch. Together, these policies are intended to bound the performance of finetuned policies and provide insight into the value of source demonstrations. Performing this study required performing six experiments that included collecting over $3{,}600$ demonstrations across five end-effectors, two distinct wrist-mounted cameras, and five tasks and then training and evaluating
about fifty policies over roughly $1{,}500$ real-robot trials.

We hypothesized that methods that remove the finger-object contact information would improve zero-shot transfer on pick-and-place tasks, but degrade on contact-critical, non-prehensile tasks. Instead, we found an even stronger result: \textbf{across all our evaluation tasks, methods that modify the source to improve visual alignment did not improve performance as they disrupted the precise contact information}.

Our contributions are:
\begin{enumerate}
  \item A taxonomy of visual adaptation strategies along four axes---where
        the intervention acts, what happens to the finger--object contact
        region, what must be known about the target during training, and what portion of the visual gap is addressed---that makes explicit
        the assumption each strategy encodes and gives a framework for
        comparing future strategies (\S\ref{sec:taxonomy}).
  \item A controlled comparison of methods that span the axes the 
        taxonomy identifies---hide, erase, and replace---against
        the unmodified-data control, across six experiments spanning prehensile and
        non-prehensile manipulation, contact with different surfaces of the
        end-effector, multiple types of wrist cameras, and conflicting embodiment-specific strategies. We evaluate under two data budgets and a variety of source and target embodiments (\S\ref{sec:setup}).
  \item Experimental findings that the representative methods for wrist-view visual alignment consistently failed to improve zero-shot and finetuning cross-gripper transfer across our evaluation tasks. We find that preserving the source data without adaptation consistently resulted in best cross-gripper transfer as it was the only method that preserved accurate contact information (\S\ref{sec:results}).
\end{enumerate}

\section{Related Work}
\label{sec:taxonomy}

\subsection{Third-Person Visual Adaptation}
From an external viewpoint the whole robot is visible and the embodiment gap
includes the arm. Mirage~\cite{chen2024mirage} renders the source robot over
the target from a URDF. Phantom \cite{lepert2025phantomtrainingrobots} applies a similar idea to human video, inpainting the human arm out and rendering a robot arm in its place. RoVi-Aug~\cite{chen2024roviaug} uses a generative model to visually swap the robot arm, and OXE-AugE \cite{ji2026oxeauge} scales simulator-based cross-painting to augment Open X-Embodiment~\cite{open_x_embodiment_rt_x_2023}. Shadow~\cite{lepert2024shadow}
overlays a segmentation mask of both the source and target robot. MV-UMI \cite{rayyan2026mvumi} adds a third-person camera to UMI and erases the human demonstrator, and the robot at deployment, by blending in a static background frame, while explicitly keeping the gripper in view. UniLatent \cite{ding2026unilatent} avoids pixel editing altogether, aligning a source-robot encoder to a frozen target-robot encoder so the policy acts on a shared latent observation. These methods address a
different setting than ours by changing the observation of the robot as a whole, rather than just the end-effector wrist-view.

\subsection{Egocentric Cross-Embodiment Visual Adaptation}
In egocentric video, the human arm and hand occupy a large, moving region of
the frame. Several works replace the human with a robot: Masquerade
\cite{lepert2025masquerade} extends Phantom's pipeline to in-the-wild
video, inpainting both arms and overlaying a rendered bimanual robot.
H2R \cite{li2025hr} composites rendered robot arms into large-scale
egocentric datasets for visual pretraining, and HumanEgo
\cite{humanego2026} inpaints the arm and renders a virtual gripper
to train policies from human video alone. EgoMimic
\cite{11127989} instead hides the embodiment, masking the
human arm and robot manipulator before co-training.  Others avoid editing the image: EgoBridge
\cite{NEURIPS2025_434756a7} aligns human and robot policy
latents with optimal transport,
EgoZero \cite{liu2025egozerorobotlearningsmart} trains on morphology-agnostic point
representations, and HAT \cite{pmlr-v305-qiu25a} co-trains on unedited human
data, treating the human as another embodiment. Like third-person
methods, these act on an observation in which the end-effector is a
variable part of a wide view.

\subsection{Cross-Embodiment Visual Transfer Through Scale}
Multi-embodiment datasets \cite{open_x_embodiment_rt_x_2023, khazatsky2024droid, lyu2026lda}, and the generalist policies trained on them \cite{octo_2023, doshi2024scaling, BlackK-RSS-25, ICLR2025_49f80e4d} address the same gap through scale and by standardizing observation and action spaces. Other works remove the embodiment from the interface: RDT2 \cite{liu2026rdt} scales embodiment-agnostic UMI data to over $10,000$ hours and deploys zero-shot to unseen arms, but requires the same gripper and wrist camera, and LAP \cite{ZhaL-RSS-26} represents actions in natural language to transfer zero-shot to unseen robots. The visual gap between end effectors decreases with scale, but such methods still have the question of whether to transform their observations for better visual alignment, which OXE-AugE \cite{ji2026oxeauge} explores by augmenting pick-and-place datasets with rendered embodiments. Small-scale datasets like the ones in this study identify which adaptation strategies are useful. If an adaptation strategy does not improve policies in the low-data regime where we would expect it to be most important, there is little reason to believe it would be more effective at a larger scale.

\subsection{Wrist-Camera Methods}
\label{sec:wrist}

\textbf{Hide.} Kim et al.~\cite{kim2022giving} zero out a fixed image band over the hand or gripper so that human and robot demonstrations can be co-trained. Cloak~\cite{piseno2026cloak} hides the end-effector by dropping vision patches corresponding to the gripper from the attention mechanism. In this method, the end-effector silhouette is rendered at the recorded jaw width through the camera intrinsics, downsampled to the ViT patch grid, and the corresponding tokens are excluded from attention at training and inference, with additional mask-shape randomization. Our implementation details can be found in Appendix~\ref{app:implementation} (Hide).

\textbf{Erase.} To our knowledge no
prior work evaluates erasing the end-effector from the wrist view as a
transfer strategy in its own right; we include it as the data-side
counterpart of hiding. Implementation details are in Appendix~\ref{app:implementation} (Erase).

\textbf{Replace.} There are two ways to perform replacement: replacing the source embodiment with the target embodiment during dataset creation, or replacing the target embodiment with the source embodiment during inference. Mirage~\cite{chen2024mirage} replaces the target embodiment with the source embodiment. It is primarily a
third-person method but includes a wrist-only ablation where the source gripper is rendered from the URDF. DexUMI~\cite{xu2025dexumi} and
RwoR~\cite{heng2025rwor} replace the source end-effector with the target end-effector. DexUMI composites captured images
of a dexterous hand over human-hand demonstrations, while RwoR trains an
image-to-image diffusion model on paired human-hand and UMI-gripper
demonstrations to translate one into the other. Implementation details are in Appendix~\ref{app:implementation} (Replace).

\section{Method Taxonomy}
\begin{figure}[t]
\centering
\vspace{2mm}
\includegraphics[width=\columnwidth]{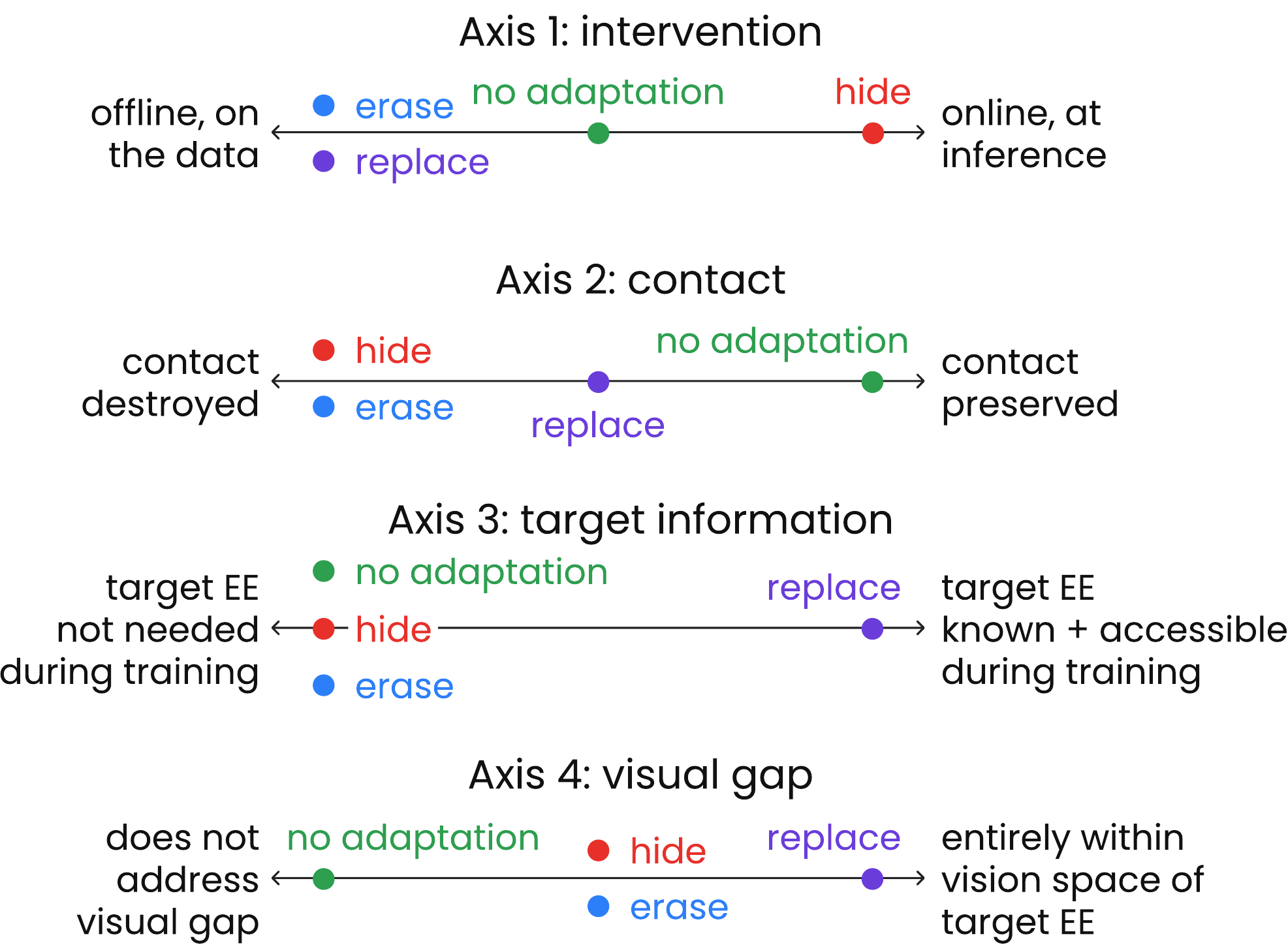}
\vspace{-4mm}
\caption{\textbf{Method Taxonomy.} Each row is one axis of our method taxonomy and the four representative strategies are
partitioned by their relative tradeoffs. Hide and erase differ only in Axis 1 in where the intervention occurs. Replacement (source to target version) is the only method that requires knowledge of the target at training time (Axis 3). No adaptation is the only strategy that preserves the observed contact
region. Methods that address the visual gap interrupt contact signal.}
\vspace{-2mm}
\label{fig:taxonomy}
\end{figure}

We organize the adaptation strategies (no adaptation, hide, erase, and the version of replacement that transfers to the target embodiment) along four method taxonomy axes (Fig.~\ref{fig:taxonomy}). These axes help decompose the relative tradeoffs of each strategy: in implementation, how they enable transfer, and what information they sacrifice in doing so. Our methods of adaptation span the axes and encompass the full range of adaptation strategies.

\textbf{Axis 1: Where the intervention acts.} Offline, data-side methods
(erase, RoVi-Aug~\cite{chen2024roviaug} replace, DexUMI~\cite{xu2025dexumi} replace) transform the
dataset before training. Their output is an ordinary set of images and
actions, so the policy architecture is unchanged and the transformation
composes with any policy class. Inline, model-side methods
(Cloak~\cite{piseno2026cloak} hide, Mirage~\cite{chen2024mirage} replace) act at inference time; they require the end-effector's location in the image at
every step, but can adapt to whichever hardware is currently attached. The offline route pays a one-time preprocessing cost; the inline route pays
a per-inference cost for flexibility.

\textbf{Axis 2: What happens to the contact region.} The end-effector region
of the wrist image is not uniform in value. Most of it is an unchanging
silhouette carrying no task-relevant information. However, the portion in contact with the object is different: deformation in the finger and the object-finger contact boundary provides information about whether contact is made, what part of the finger geometry is in contact, and whether the object has slipped. A strategy either \emph{removes} this
signal (hiding~\cite{piseno2026cloak,lepert2024shadow}, erasure), \emph{re-synthesizes} it in the target end-effector's appearance (replacement), or \emph{preserves} it in the source end-effector's
appearance (no adaptation).

\textbf{Axis 3: What target info is used during training.} Hiding requires no
information about the target during training and transfers to end-effectors at
inference by applying a mask for that gripper. Erase likewise requires nothing about the target during training as it simply inpaints whatever source end-effector is present. For zero-shot deployment, any target end-effector can be inpainted. Replacement requires an appearance
model of the target, which may be rendered from geometry or captured by
camera. This axis determines the deployment scenario: hiding and erasure suit a
target that is unknown or changes frequently; replacement suits a fixed target
whose appearance is known in advance.

\textbf{Axis 4: How the visual gap is addressed.} Replacement removes the visual gap by transforming the source data into the target gripper visual space~\cite{chen2024roviaug}. Hide and erase reduce the visual gap by removing it. Methods that align the visual space often come at the cost of destroying contact information.

\begin{figure*}[t]
\centering
\vspace{2mm}
\includegraphics[width=\textwidth]{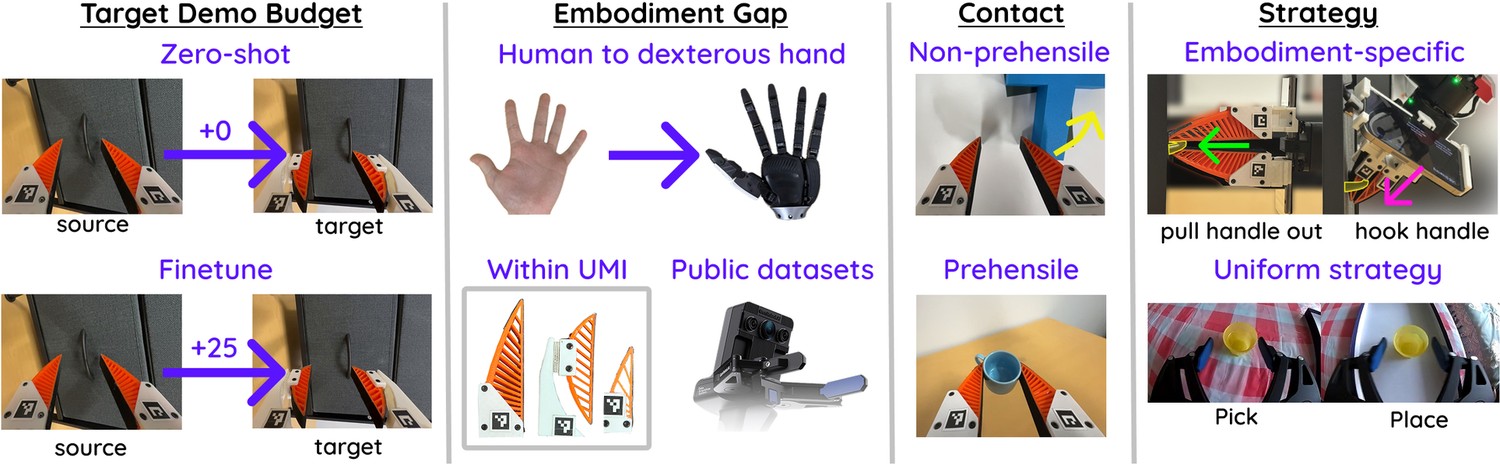}
\caption{\textbf{Comprehensive evaluation of gripper transfer.} To rigorously study gripper transfer we consider multiple evaluation criteria. We ablate the amount of training data available on the target embodiment, source and target embodiments, contact modes, and manipulation strategies.}
\label{fig:evaluation}
\vspace{-4mm}
\end{figure*}
\section{Experimental Design}
\label{sec:setup}

Our experiment design evaluates cross-gripper transfer under varying quantity of demonstration data on the target embodiment, a variety of source and target embodiments, different task contact modes, and under conflicting embodiment-specific manipulation strategies (Fig.~\ref{fig:evaluation}).

\subsection{Problem Setting}

Each experiment has one or two source end-effectors $g_\src$ and one target
$g_\tgt$. A demonstration dataset collected with $g_\src$ is
$\mathcal{D}_\src = \{\tau^{(i)}\}_{i=1}^{N}$ with
$\tau = ((o_1,a_1),\dots,(o_T,a_T))$, where $o_t$ is the wrist image and
$a_t = (T^{\mathrm{EE}}_t, w_t) \in SE(3)\times\mathbb{R}$ is the end-effector
pose and metric jaw width. Following~\cite{chi2024umi}, the policy observes a
short relative-pose history and predicts a receding-horizon action
trajectory.

The embodiment gap decomposes into a \textbf{visual gap} (end-effector pixels
differ through camera intrinsics, extrinsics, and gripper geometry), a
\textbf{kinematic gap} (tool-center-point offset and jaw range), and a
\textbf{strategy gap} (grippers complete a task differently because their
finger geometry differs). Every representative approach in Section~\ref{sec:taxonomy}
addresses the visual gap only; we close the kinematic gap during execution,
and the drawer experiment probes the strategy gap (\S\ref{sec:drawer}).

To close the kinematic gap, we define each gripper's TCP at the fingertip
with a common orientation, so TCPs differ only by a translation (due to finger length and height), and we
express actions in the source TCP frame during training but command them to
the target TCP at deployment. The heuristic is that transfer is more likely to
succeed when the target's fingertips follow the source's fingertip
trajectory; Cloak~\cite{piseno2026cloak} applies the same idea to absolute
actions through forward and inverse kinematics. Relative actions cannot fix
absolute fingertip positions, but they preserve fingertip-centric motion: a
pure rotation about a long finger's tip would become a rotation plus a
translation at a shorter finger's tip if the TCP were left at the source's,
whereas moving the TCP to the target's fingertip keeps it a pure rotation.
Jaw widths are metric and need no remapping. An ablation on the drawer task (\S\ref{sec:drawer}) supports this choice: deploying the policy zero-shot on UMI-FT (target gripper) with its own TCP succeeds in $73\%$ of trials, against $57\%$ when commanded to the Default UMI TCP (first source gripper) and $50\%$ when commanded to the UMI-Air TCP (second source gripper).

\subsection{What Is Held Constant}
We fix everything not under study: identical source demonstrations, TCP correction, policy
architecture and hyperparameters, evaluation scenes, and initial-state
randomization. Every strategy is trained using the U-Net architecture from Diffusion Policy~\cite{chi2023diffusion} with a CLIP-pretrained ViT-B/16 encoder at $224\times224$
input. We follow the action space from~\cite{chi2024umi} with a prediction horizon of $16$ steps of which $14$ are executed.
\subsection{Hardware}
Our hardware varies by experiment. Our first three experiments use the iPhUMI handheld data collection interface~\cite{patel2026bpp} with varying finger designs. We use the \textbf{default UMI} fingers~\cite{chi2024umi}, the fingers from \textbf{UMI-FT}~\cite{choi2026inthewildcompliantmanipulationumift}, and a short-finger
variant from \textbf{UMI-Air}~\cite{gupta2025umi}. All share a camera mount and iPhone camera for wrist observations, meaning the visual gap is isolated to the finger variations. The fourth experiment transfers a policy from the \textbf{GenRobot} gripper to the iPhUMI gripper with the default UMI fingers. The GenRobot camera intrinsics and extrinsics differ from iPhUMI as does the finger design. Experiments using the iPhone use the main and ultrawide camera observations in the policy, and the GenRobot experiments use the stereo camera pair. The fifth experiment tests transfer across cameras: using demos on a default UMI gripper equipped with a \textbf{GoPro} camera, we test deployment on the same gripper using an \textbf{iPhone}. This experiment allows us to isolate the effect of a visual gap when hardware is kept constant. Our sixth experiment transfers \textbf{human hand} data captured with a wrist-mounted iPhone to an \textbf{XHand} dexterous hand. This experiment evaluates transfer under a larger morphology and visual appearance gap while keeping the camera constant.

\subsection{Protocol}
Each strategy is pretrained on the full set of source demonstrations for
its task---$592$ for Cup Saucer ($290$ Default UMI, $302$ UMI-FT), $1,572$
for Push-T ($770$ Default UMI, $802$ UMI-FT), $181$ for Drawer Opening ($78$ Default UMI, $103$
UMI-Air), $286$ for GoPro to iPhone transfer, $142$ for Recycling, and $765$ for GenRobot to UMI---and
evaluated on the target under two budgets: \textbf{zero-shot}, and
\textbf{finetuned} on 25 target demonstrations. The transformation under
study is applied to the source data only. In the zero-shot condition it is
also applied to the target's observations at deployment, since the policy has
never seen the target. In the finetuned condition the 25 target
demonstrations and the deployment observations are unmodified for every
strategy; the finetuned condition therefore asks whether a transformed
pretraining set is a better initialization for adapting to the real target
than an untransformed one. Two controls bound the comparison. An
\textbf{oracle} policy trained from scratch for the target end-effector gives the
performance ceiling on the target embodiment; we collect data on the target embodiment until performance saturates. A policy trained \textbf{from scratch} on the 25 target
demonstrations alone gives the floor to isolate the benefit of the pretraining data from other embodiments. Each reported number is a success rate over $30$
trials with randomized initial states; the success criterion for each task is
given with the task in Section~\ref{sec:results}.

\section{Results}
\label{sec:results}

We present the tasks in the order they were conducted, because each was
chosen in response to the previous result.

\begin{figure}[t]
\centering
\vspace{2mm}
\includegraphics[width=\columnwidth]{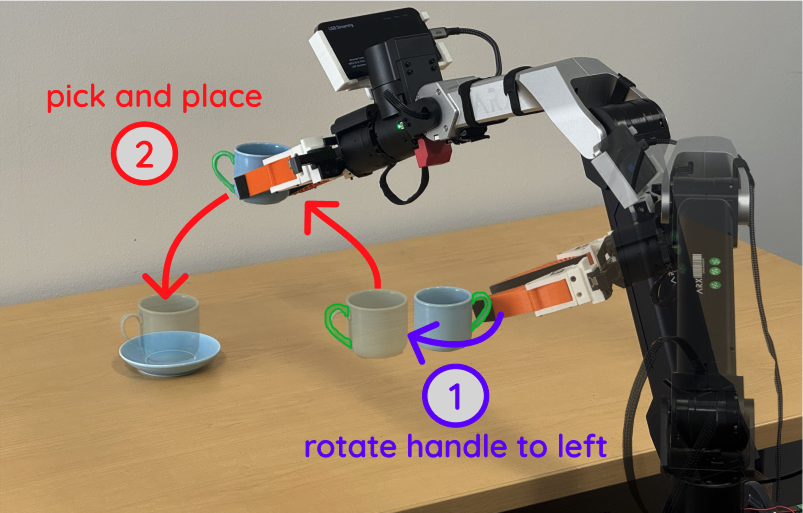}

\vspace{0.5em}
\includegraphics[width=\columnwidth]{figs/res_cup.pdf}
\caption{\textbf{Cup saucer: transferring precise non-prehensile and prehensile behaviors.} \emph{Top:} when the handle points right the cup
must first be rotated---non-prehensilely, with the outer surface of the open
gripper---then picked and placed on the saucer. A single episode contains both
contact regimes, and the policy must read the handle's position to decide
whether the rotation is needed. \emph{Bottom:} success rate over 30 trials;
the dashed line is a policy trained from scratch on the 25 target demonstrations and the dotted line is the oracle policy trained and evaluated on the target.}
\vspace{-2mm}
\label{fig:cup}
\end{figure}

\subsection{Cup Saucer: Initial Study}
\label{sec:cup}
The task is to place a cup on a saucer with its handle facing left. The cup
is presented in either orientation with a randomized position; when the handle points right the policy
must first rotate it using the outer surface of the open gripper, then grasp
and place it (Fig.~\ref{fig:cup}). A trial succeeds if the cup is grasped with its handle facing left and ends
upright on the saucer. We chose this as the first task because it is encompassing: precise outer finger non-prehensile contact to reorient the handle, a grasp on a rigid object, and a placement tolerance tight enough that alignment matters.

Source demonstrations are with Default UMI and UMI-FT; the target
is UMI-Air. The strategy gap is small: all three end-effectors share an overall strategy, with minor low-level contact variations due to differing finger geometry. 

We find that the visual gap is substantial: an oracle UMI-Air policy (469 demos on UMI-Air) succeeds in $93\%$ of
trials, and the unmodified source policy deployed zero-shot on UMI-Air
succeeds in $53\%$. The adapted strategies were expected to close this visual gap, but instead widened it: hide $7\%$, replace $27\%$, and erase $17\%$. Any benefit from reducing the visual gap was outweighed by the loss of contact information.

With finetuning on 25 target demonstrations the differences vanish. No adaptation
($93\%$), hide ($93\%$), replace ($97\%$), and erase ($97\%$) all reach the oracle performance with only $\sim\!5\%$ of the target data used to train the oracle policy.
Further, 25 target demonstrations
alone reach only $60\%$. Together, these findings suggest that the pretraining information on other grippers can greatly reduce the data requirement for the target embodiment.

\finding{Despite not addressing the visual gap, unmodified source data transfers better zero-shot than any adapted version. We hypothesize that the precise contact information is valuable even though it is for a different embodiment. With 25 finetuning demonstrations all methods can achieve oracle performance, confirming source data provides tremendous value.}

Given that all methods finetuned on 25 demos achieved oracle performance, we aimed to design a task to separate the methods during finetuning. Given many of the methods remove precise contact information, we anticipated this separation will happen most in a task relying heavily on outer finger non-prehensile contact under varying finger geometry.

\begin{figure}[t]
\centering
\vspace{2mm}
\includegraphics[width=\columnwidth]{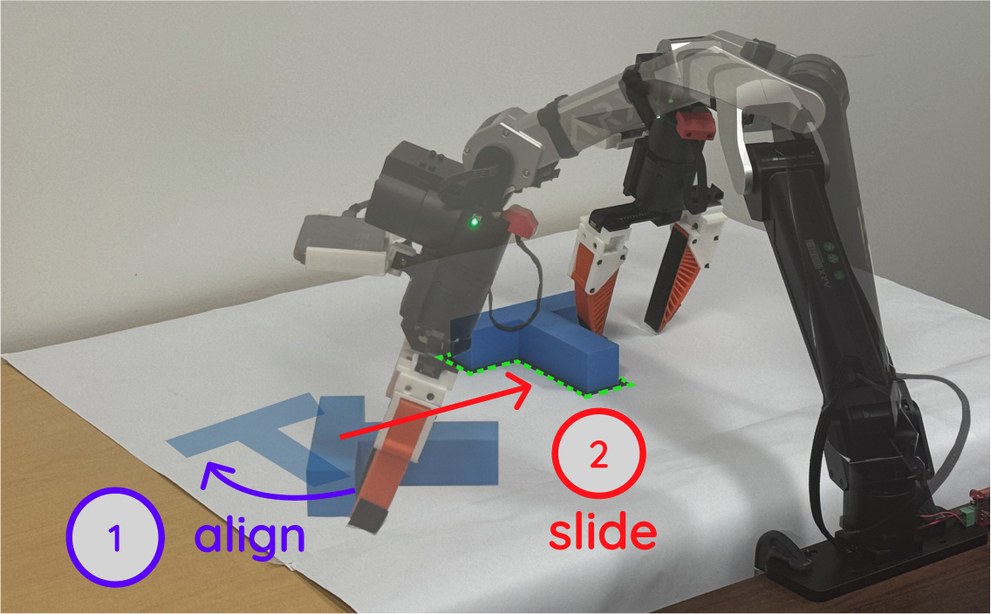}

\vspace{0.5em}
\includegraphics[width=\columnwidth]{figs/res_tblock.pdf}
\caption{\textbf{Push-T: transferring contact-rich non-prehensile manipulation.} \emph{Top:} the block is brought to the printed
target pose in two phases---aligning its orientation, then sliding it into
place---using the outer surface of the open gripper. This task depends on precise non-prehensile contact with the outside of the finger. \emph{Bottom:} success rate over 30 trials.}
\vspace{-4mm}
\label{fig:tblock}
\end{figure}

\begin{figure*}[t]
\centering
\begin{minipage}[c]{0.49\textwidth}
\centering
\includegraphics[width=\linewidth]{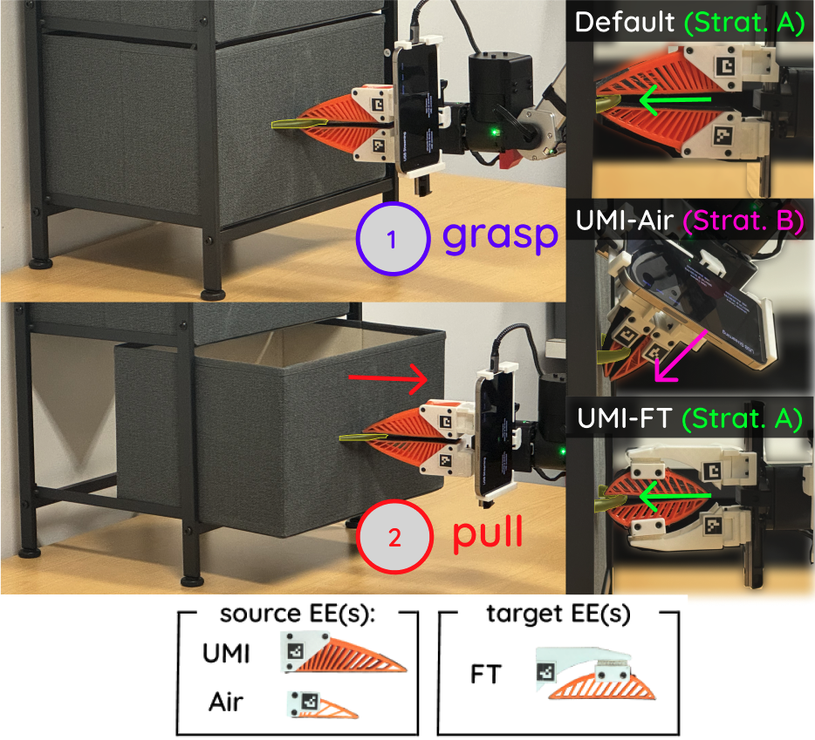}
\end{minipage}\hfill
\begin{minipage}[c]{0.49\textwidth}
\centering
\vspace{2mm}
\includegraphics[width=\linewidth]{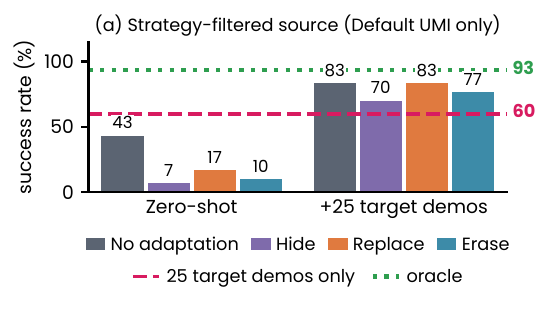}\\[0.15em]
\vspace{-2mm}
\includegraphics[width=\linewidth]{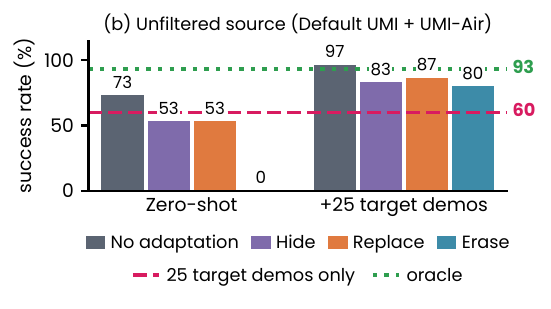}
\end{minipage}
\vspace{-2mm}
\caption{\textbf{Drawer opening: transfer under conflicting source strategies.} \emph{Left:} the manipulation strategy depends on the finger type. Default UMI and UMI-FT are too thick to enter
the handle and pull on its face; UMI-Air fits inside and hooks downward. UMI-FT should follow the strategy from the default UMI finger. \emph{Top right (a):} success rate over 30 trials when pretrained
on the strategy-filtered source (Default UMI only, $78$ demonstrations).
\emph{Bottom right (b):} the same when pretrained on the full source (Default UMI and
UMI-Air, $181$ total demonstrations).}
\vspace{-2mm}
\label{fig:drawer}
\end{figure*}

\subsection{Push-T: Non-prehensile Study}
\label{sec:tblock}
The task is to push a T-shaped block into a printed T region using the
outer surface of the open gripper, first aligning its orientation and then
sliding it into place (Fig.~\ref{fig:tblock}). A trial succeeds if no point
of the block lies more than $1.5$\,cm outside the print. Source
demonstrations are collected with Default UMI and UMI-FT; the target is
UMI-Air. The task is non-prehensile throughout: there is no grasp, and contact is confined to where the outside portions of the finger meet the block. It is also harder than the third-person Push-T in prior work~\cite{chi2023diffusion}, since the wrist camera observes local contact but has less visibility of the block's global pose. The outcome of each push depends on the precise point of contact and finger geometry, where small differences change the lever arm on the block and induce varying contact dynamics.

Consistent with the cup saucer task, we observe that no adaptation yields the best zero-shot performance (43\%) compared to the nearest baseline (30\%). Unlike cup saucer, we now observe a performance gap between methods after finetuning. This separation helps us isolate the differences between methods. In particular, the no adaptation method requires that the finetuning data bridge the visual gap and minor contact differences between the source and target gripper, achieving 77\%. This directly compares to replacement (50\%), which bridges the visual gap, but corrupts the contact information during pretraining. The replaced end-effector's edge does not preserve correct contact information: finger deformation, shadows, and relative position are not aware of the T-shape block geometry.

The from-scratch control is $3\%$: 25 demos alone are insufficient, emphasizing that source data is more valuable here than on the cup task, where 25 demos achieved $60\%.$

\finding{In this task, the contact gap caused by misleading contact information injected by the adaptation methods is more challenging to bridge than the visual gap under correct contact information for different fingers.}

This conclusion strengthens our finding that destroying contact information is what hurts transferability in the adaptation methods. Thus far, the overall manipulation strategy has been similar across finger types; we now consider the utility of source data when it exhibits conflicting, embodiment-specific strategies.

\subsection{Drawer Opening: Conflicting Embodiment Strategies}
\label{sec:drawer}
This task is to open a drawer by its handle (Fig.~\ref{fig:drawer}). A trial succeeds if the drawer is opened by at least two inches. Our source embodiments demonstrate conflicting manipulation strategies: default UMI pinch grasps the drawer straight on and pulls directly outward, while UMI-Air has small enough fingers to slide the finger into the handle top-down and drag outward. We evaluate transfer to UMI-FT which has a wide finger that cannot fit into the handle, forcing it to use the default UMI pinch grasp. To isolate the impact of conflicting source gripper strategies, we ablate including the conflicting UMI-Air strategy in the pretraining data.

Surprisingly, filtering the conflicting top-down gripper strategy from the pretraining mix almost universally hurt performance (Fig.~\ref{fig:drawer}). We observe this in the zero-shot case for two reasons: 1) in the unfiltered case, UMI-FT mostly still took the compatible default UMI strategy rather than the UMI-Air strategy, and 2) in the filtered case, the policy often failed to reach far enough toward the handle. Including the UMI-Air demonstrations provides an example of reaching the handle on a shorter finger which helped UMI-FT reach the handle. Including the additional embodiment could also help reduce overfitting to the default UMI finger length and visual appearance. Once finetuned with UMI-FT demonstrations, the policy always took the desired pinch grasp approach, as expected. Consistent with the prior experiments, the adaptation methods showed no improvement over the no adaptation approach.

\finding{
Zero-shot transfer under conflicting strategies is dependent on the policy choosing a feasible approach on the new embodiment. When the policy commits to the correct mode, the increased diversity in source demonstrations improves transfer.
}

Three UMI-family tasks have now produced results that suggest no adaptation is the best strategy. The next natural step is to probe a larger embodiment gap.

\begin{figure}[t]
\centering
\vspace{2mm}
\includegraphics[width=0.8\columnwidth]{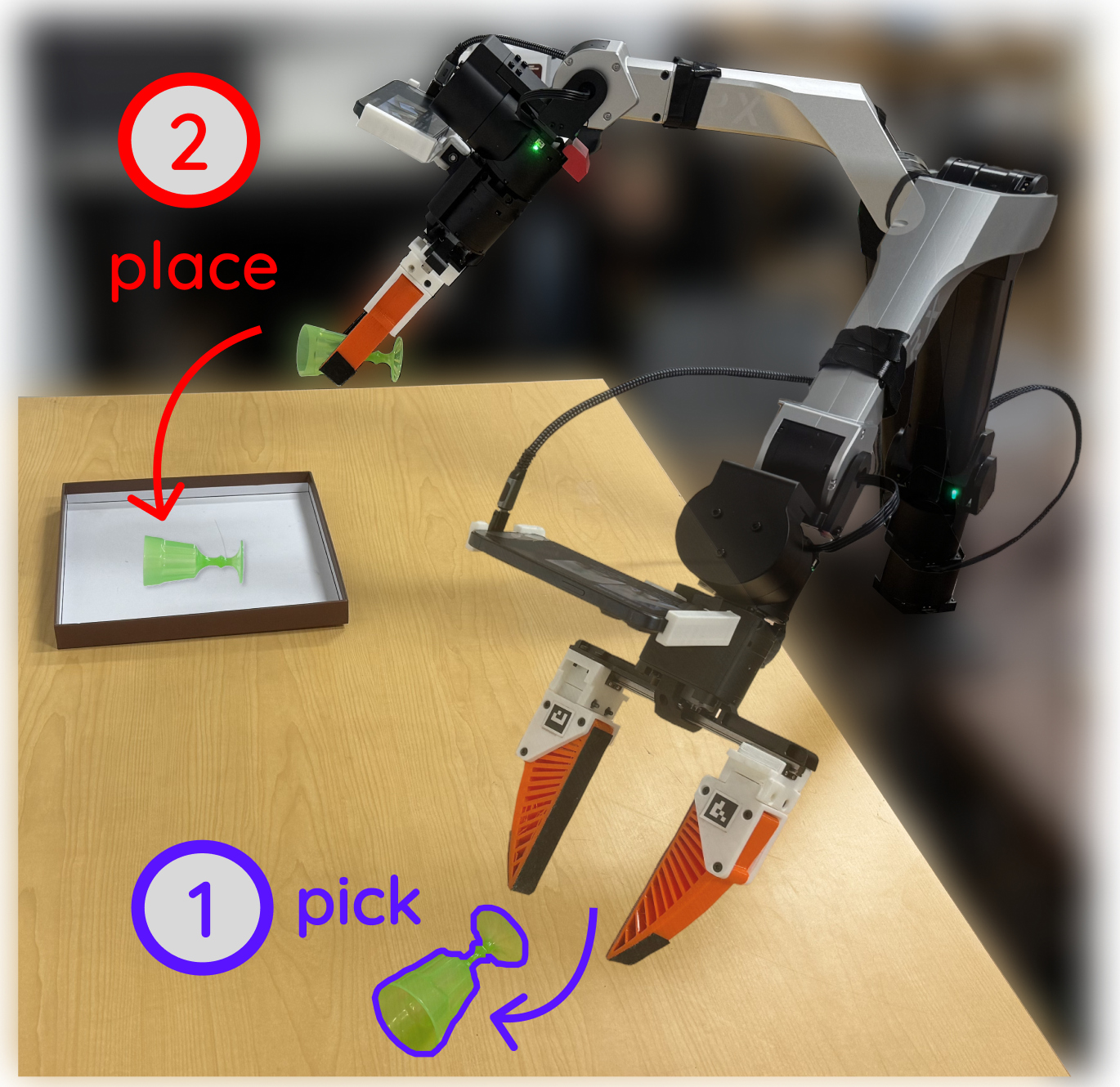}\\[3mm]
\includegraphics[width=1\columnwidth]
{figs/res_genrobot.pdf} 
\vspace{-2mm}
\caption{\textbf{Cup pick-and-place: transfer GenRobot data to iPhUMI.} A no-adaptation policy trained on $765$ GenRobot demonstrations is evaluated on its own gripper (\emph{left}) and on the iPhUMI gripper (\emph{right}), zero-shot and after finetuning on 25 iPhUMI demonstrations. The dashed line is a policy trained from scratch on those 25 demonstrations. Success rate over 30 trials.}  %
\label{fig:genrobot}
\vspace{-3mm}
\end{figure}

\subsection{GenRobot to UMI: Studying Transfer of Industrial Data}
\label{sec:genrobot}

A compelling application for gripper transfer is adapting large, commercial gripper datasets to different hardware that is readily available; however, this is challenging due to a potentially large embodiment gap. Further, the adaptation strategies in question don't transfer well if there is a change in cameras between training and deployment. For details, see Appendix~\ref{app:camera_gap} (Limitations of Visual Adaptation Across Cameras). Hence, we evaluate only no adaptation, as it is the strategy we have identified as the best thus far. We transfer a task trained from a GenRobot dataset onto the iPhUMI gripper (default UMI fingers). The task is to pick up a cup, of any type and in any orientation, and
place it in a box lid, in any orientation; a trial succeeds if the cup ends
resting on the lid (Fig.~\ref{fig:genrobot}). We collect 25 demos of the task on iPhUMI for finetuning and for the from-scratch policy. Using the GenRobot pretraining for iPhUMI yields $53\%$ against $47\%$ from scratch, a marginal improvement. Notably, the same pretrained policy deployed on the GenRobot gripper that collected the data also reaches only $53\%$. Hence, finetuning may have recovered much of the value of the source data. We attribute $0\%$ zero-shot performance to two factors: 1) the difference in camera intrinsics/extrinsics (left and right stereo on GenRobot and main and ultrawide on iPhone) and 2) the different finger geometry and appearance between grippers. %

\finding{
The large embodiment gap between GenRobot and iPhUMI prevented zero-shot transfer. Finetuning only modestly exceeded training from scratch due to the source policy's limited performance.
}

Based on this finding, we seek to understand which component of the large embodiment gap, the camera change or the gripper change, leads to the $0\%$ zero-shot performance. 

\begin{figure}[t]
\centering
\vspace{2mm}
\includegraphics[width=0.9\columnwidth]{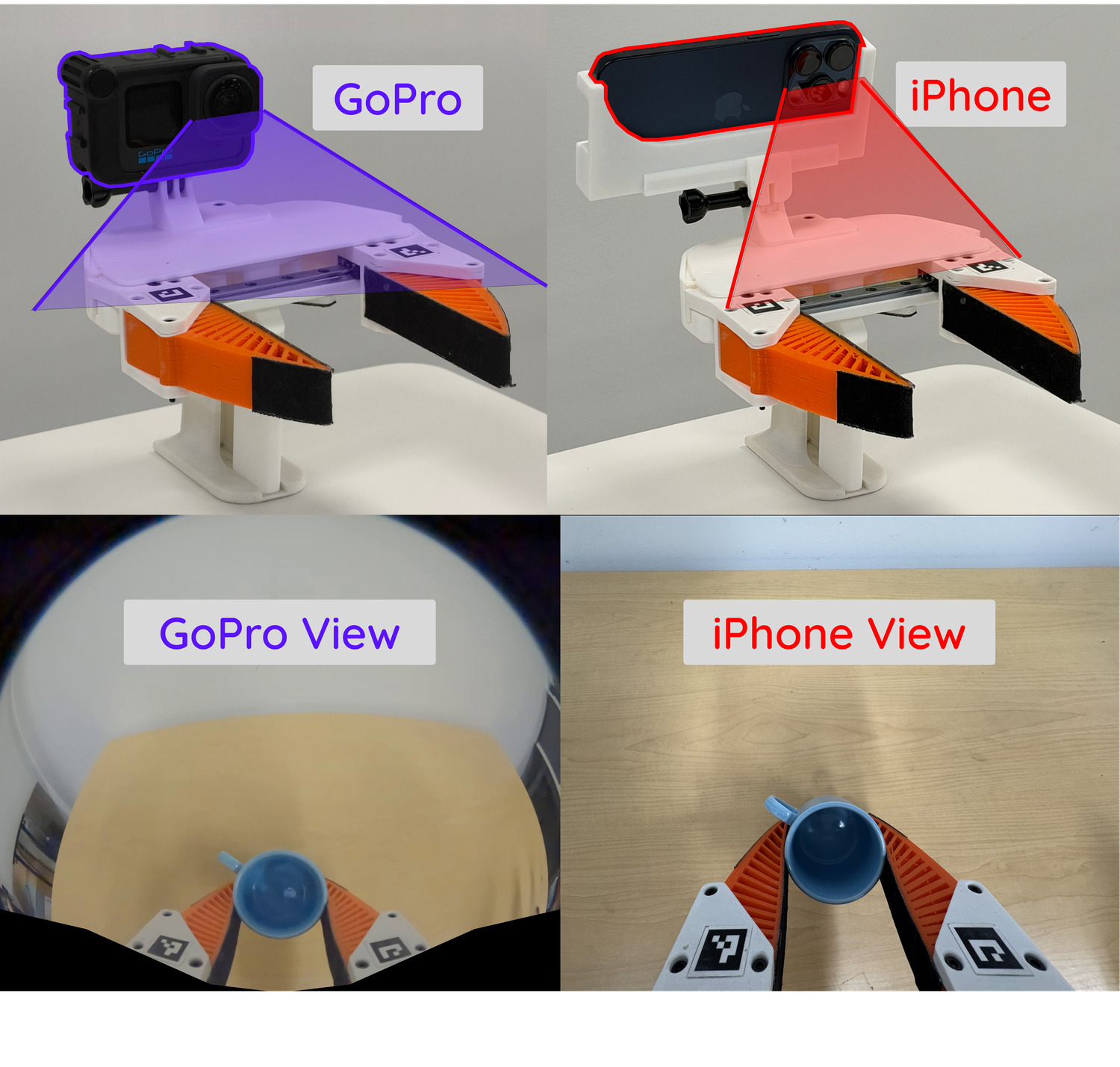}

\vspace{-1em}
\includegraphics[width=\columnwidth]{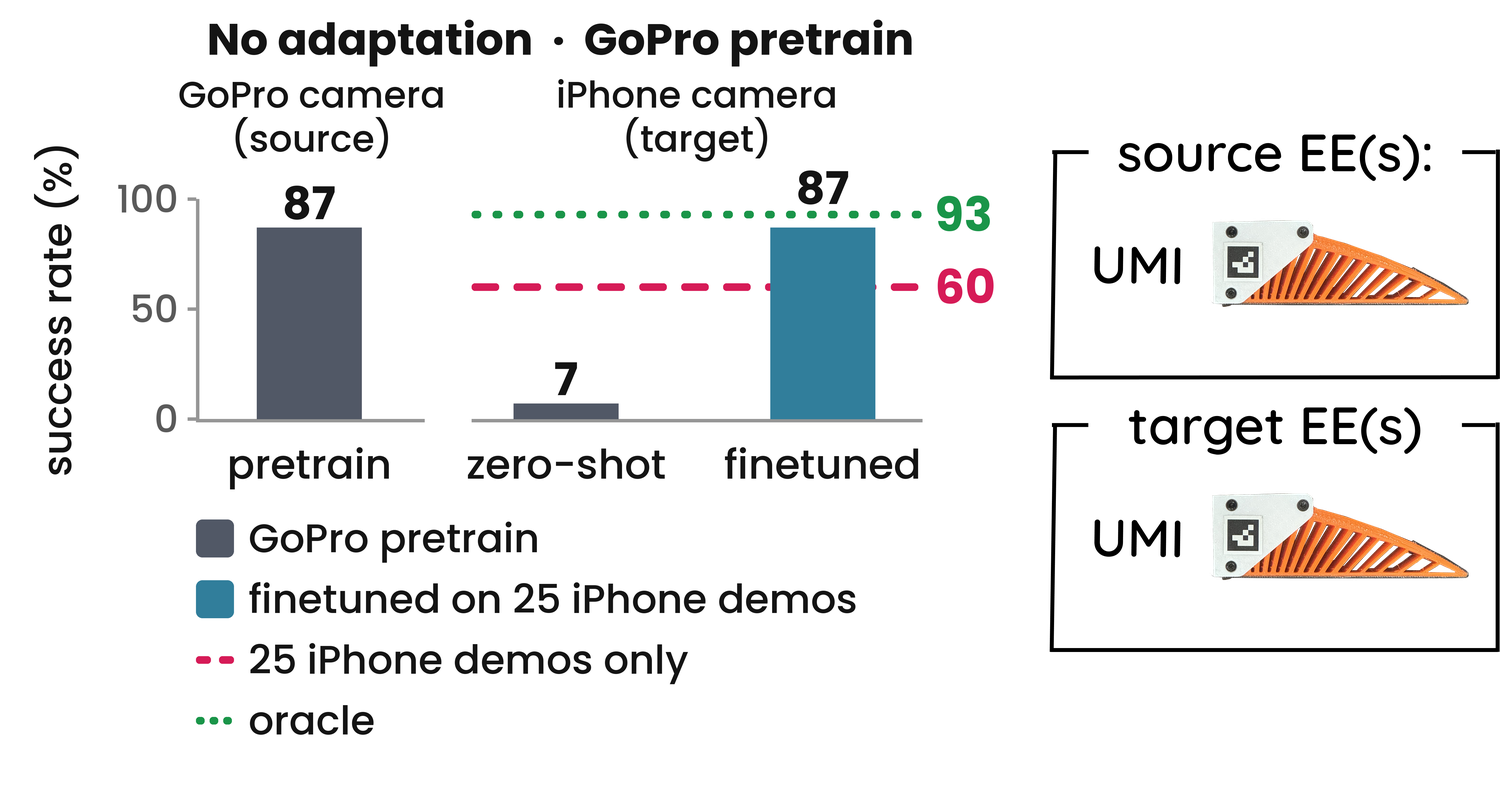}
\vspace{-4mm}
\caption{\textbf{Cup saucer: transfer across cameras on identical hardware.} \emph{Top:} the same iPhUMI gripper with a GoPro (\emph{left}) and iPhone (\emph{right}) in the camera mount, with each camera's field of view shaded, and the two cameras' views of the same scene below; the fisheye GoPro and rectilinear iPhone differ in field of view, distortion, and where the fingers fall in frame. There are two camera streams from the iPhone: main and ultrawide (ultrawide seen here). \emph{Bottom:} success rate over 30 trials for the no-adaptation policy trained on GoPro demonstrations, evaluated on the GoPro (\emph{left}) and on the iPhone zero-shot and after finetuning on 25 iPhone demonstrations (\emph{right}). The dashed line is a policy trained from scratch on those 25 demonstrations; the dotted line is the oracle.} 
\vspace{-3mm}
\label{fig:camera}
\end{figure}

\begin{figure}[t]
\centering
\vspace{2mm}
\includegraphics[width=1\columnwidth]{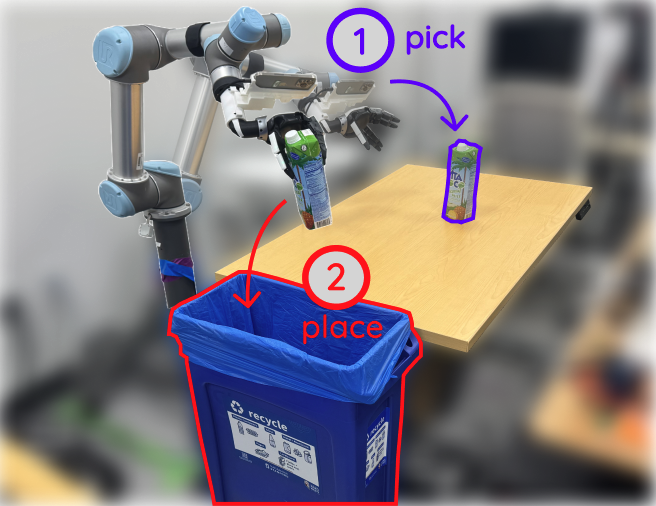}

\vspace{1em}
\includegraphics[width=\columnwidth]{figs/res_recycle.pdf}
\vspace{-4mm}
\caption{\textbf{Recycling: human to dexterous hand transfer.} \emph{Top:} a carton is picked from the table and
placed in a recycling bin. Source demonstrations are collected with a human
hand; the target is an XHand dexterous hand. \emph{Bottom:} success rate over
30 trials. No strategy succeeds zero-shot; the dashed line is a policy trained
from scratch on 25 target demonstrations.}
\vspace{-3mm}
\label{fig:recycle}
\end{figure}

\subsection{GoPro to iPhone: Isolating Camera Effect}
\label{sec:gopro}
The GenRobot result conflates two changes, the camera and the gripper. To isolate the camera, we return to the cup saucer task from the first experiment and hold the end-effector fixed (Default UMI fingers), changing only the wrist camera: source demonstrations are recorded with a GoPro in the UMI camera mount, and the policy is deployed with the iPhone (Fig.~\ref{fig:camera}). The gripper, fingers, TCP, task, and success criterion are unchanged from \S\ref{sec:cup}, so the visual gap is isolated to camera intrinsics and extrinsics. The two views differ substantially: the GoPro's fisheye sees a wide field with the fingertips near the bottom of a circular image, while the iPhone sees a narrower rectilinear view with the fingers filling the lower frame. Again, we only study no-adaptation as adaptation strategies struggle with changes in cameras.
Zero-shot, the GoPro-trained policy succeeds in 7\% of trials on the iPhone. After finetuning on 25 iPhone demonstrations, it reaches 87\% compared to the 93\% Oracle performance. 
\finding{A camera change alone, with an identical end-effector, is sufficient to rule out consistent zero-shot transfer. Finetuning on 25 target demonstration recovers most of the source data's value.}
Having isolated the camera, we next hold the camera fixed and vary the gripper.

\subsection{Recycling: Human Hand to Dexterous Hand}
\label{sec:hand}
In this dexterous hand experiment, we fix the camera to be the iPhone, but vary the gripper hardware (human to dexterous hand). This enables us to test whether a change in hardware alone bars zero-shot transfer.
The task is to pick a drink carton from a table and place it in a recycling
bin (Fig.~\ref{fig:recycle}). A trial succeeds if the carton ends inside the
bin. Source demonstrations are collected with a human hand wearing a
wrist-mounted iPhone; the target is an XHand dexterous hand with the same
camera and a camera mount designed to visually align the wrist mount's pose (Fig.~\ref{fig:teaser}). All four strategies are evaluated, using the human-hand variant of the replacement
pipeline (\S\ref{app:replace}).

Zero-shot, no strategy succeeds: every condition is $0\%$ (Fig.~\ref{fig:recycle}). After
finetuning on 25 XHand demonstrations, we again see the result that no adaptation achieves the best performance. Training from scratch achieved only $10\%$, while finetuning achieved up to 83\%.

Paired with our findings from the GenRobot to UMI and GoPro to iPhone experiments, we conclude that for large embodiment gaps, zero-shot transfer is simply not viable. Further, a large morphological gap and a large camera gap both individually prevent zero-shot deployment when isolated. 

\finding{The evaluated methods do not achieve zero-shot transfer on this task due to the substantial embodiment gap, even when the camera is constant. Human hand pretraining has a pronounced impact on dexterous hand finetuning in this pick-and-place task despite substantial visual and morphological gap. } %

\section{Conclusion}

Existing methods find narrow cases where their visual adaptation methods benefit transfer. 
In our study, we reach the surprising conclusion that leaving the source pretraining data unmodified enables the most effective zero-shot and finetuning performance across four controlled experiments. We attribute the poor performance of such methods to two reasons: 1) the high contact complexity in our manipulation tasks and 2) the adaptation methods minimize the visual gap at the expense of physically correct contact information. Our result is especially surprising in the low embodiment diversity regime we study, where adaptation methods should be most useful.
In the zero-shot regime, two of our experiments demonstrate both a large morphological gap and a large camera gap independently prevent zero-shot transfer. However, after finetuning, source data on different end-effector embodiments improves policies even across a large gap. 
Policies pretrained on demonstrations collected with the source end-effectors and then finetuned on just 25 demonstrations collected with the target end-effector consistently matched or outperformed policies trained from scratch on hundreds of target-end-effector demonstrations.
Future work should investigate how action space representation impacts cross-gripper transfer; one possible explanation for why prior work found cases where adaptation methods outperform no changes is that our policies act in a relative end-effector frame with no absolute proprioceptive state in the observation. On the other hand, works like CLOAK have a tip retargeting procedure. Camera viewpoint may also explain why visual adaptation helped in some prior studies. Gripper–object contact cues may be less visible in third-person views than in our wrist-camera views, so modifying the image can narrow the visual gap between entire arms while removing fewer useful cues. Beyond vision, future work should examine how policies that use contact, tactile, or force–torque sensing transfer across embodiments.

\section*{Acknowledgment}
We would like to thank the members of REALab for their feedback, guidance, and support through the entirety of the project. We thank Huy Ha for his help with project and experiment ideation. We thank Zhanyi Sun, Juntao Ren, and Max Du for their data collection and model training advice for the various tasks. We are also grateful for Yihuai Gao, Chiling Han, and Jeff Liu for providing support for the GenRobot experiment, as well as for their help with the ARX controller and logging. 

This work was supported in part by the NSF Award \#2143601, \#2037101, and \#2132519, Amazon. The views and conclusions contained herein are those of the authors and should not be interpreted as necessarily representing the official policies, either expressed or implied, of the sponsors. 
\bibliographystyle{IEEEtran}
\bibliography{refs}

\appendices

\twocolumn[{%
        \begin{minipage}{\textwidth}
        {%
            \centering
            \includegraphics[
                width=0.95\textwidth,
                height=0.43\textheight,
                keepaspectratio
            ]{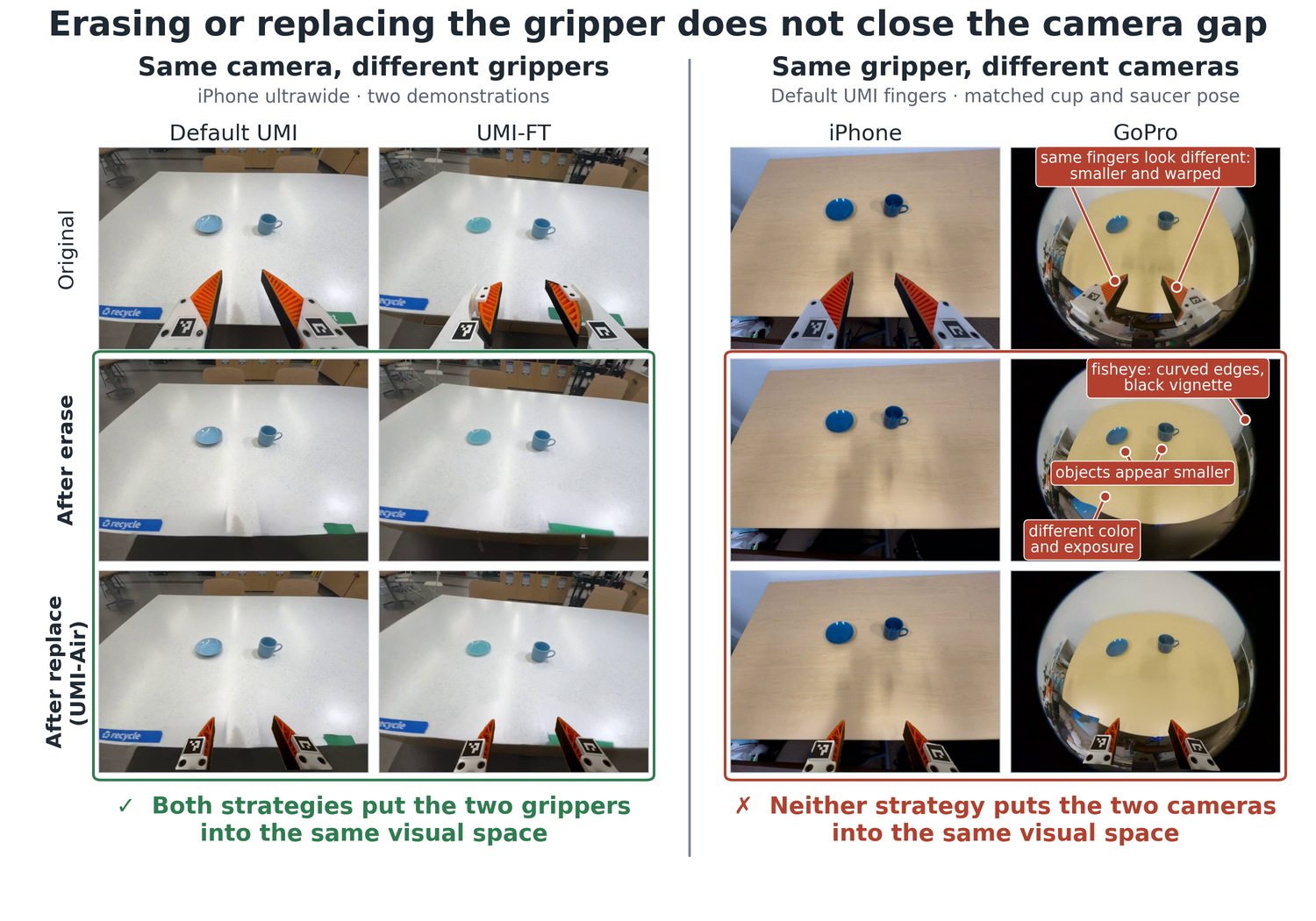}
            \par
        }

        \vspace{0.5em}

        \refstepcounter{figure}\label{fig:camera_gap}%
        {\footnotesize\textbf{Fig.~\thefigure.\quad Limitations of visual
        adaptation across cameras.} \emph{Left:} erasing
        or replacing different end-effectors observed
        through the same wrist camera reduces differences
        in end-effector appearance. \emph{Right:} applying
        the same transformations to observations of an
        identical end-effector through different wrist
        cameras leaves substantial differences in object
        scale, lens distortion, field of view, and color.
        Neither transformation explicitly addresses the
        camera-induced visual gap.\par}
    \end{minipage}
    \vspace{1em}
}]

\section{Limitations of Visual Adaptation Across Cameras}
\label{app:camera_gap}

The visual adaptation methods considered in this work address
differences in end-effector appearance but do not account for
differences in camera intrinsics or extrinsics. As shown in
Fig.~\ref{fig:camera_gap}, erasing or replacing the end-effector
reduces the visual gap between grippers that share a wrist
camera. However, when the camera changes, substantial
differences in object scale, lens distortion, field of view,
and color remain even after adaptation. Consequently, aligning
end-effector appearance alone is insufficient to align the
source and target observation distributions across cameras.
This motivates our decision to evaluate only the no-adaptation
strategy in the GenRobot-to-UMI and GoPro-to-iPhone experiments.

\section{Implementation of Visual Adaptation Strategies}
\label{app:implementation}

We implement three representative visual adaptation
strategies---hide, erase, and replace---and compare them
against an unmodified-data control. Below, we describe
the implementation of each strategy.

\subsection{No Adaptation}
\label{app:no_adaptation}

For the no-adaptation control, we leave the wrist-camera
observations unmodified throughout pretraining, finetuning,
and deployment. The policy must learn to transfer across
end-effector appearances without explicit visual alignment.

\subsection{Hide}
\label{app:hide}

Our implementation of hide follows the masking mechanism
introduced by Cloak~\cite{piseno2026cloak}, in which vision
tokens corresponding to the end-effector are excluded
from the attention mechanism of the visual encoder.

For parallel-jaw grippers, we render the end-effector
silhouette from its CAD model using the recorded jaw
width and camera intrinsics. Unlike Cloak, which renders
the end-effector from a URDF, we render directly from
the CAD model, as the jaw is the only articulation.
The resulting silhouette is mapped to the patch grid
of the ViT encoder, and the corresponding vision tokens
are excluded from attention.

For the human-hand experiment, we instead use learned
segmentation to obtain the end-effector mask. Although
our policy architecture differs from that of Cloak,
we leverage the same masking mechanism within our
CLIP-pretrained ViT-B/16 encoder.

\subsection{Erase}
\label{app:erase}

Our implementation of erase removes the end-effector
from the wrist-camera observations and inpaints the
resulting region. We first detect the end-effector
using Grounding DINO~\cite{liu2024groundingdino} and
propagate the segmentation mask throughout the episode
using SAM~2~\cite{ravi2024sam2}. We then dilate the
resulting mask before providing it to an inpainting model.

We use two different inpainting models depending on
the experimental setting:

\begin{itemize}
    \item \textbf{Zero-shot transfer.} We use
    LaMa~\cite{suvorov2022lama}, a lightweight image
    inpainting model, because the end-effector must be
    erased from observations during both training and
    real-robot deployment.

    \item \textbf{Transfer with finetuning.} We use
    MiniMax Remover~\cite{zi2025minimax}, a more
    computationally expensive video inpainting model
    that provides greater temporal consistency.
    Since erasure is performed only on the pretraining
    dataset in this setting, the additional computational
    cost does not affect deployment.
\end{itemize}

\subsection{Replace}
\label{app:replace}

Our implementation of replace transforms the appearance
of the source end-effector into that of the target
end-effector, following the direction of visual
adaptation used by DexUMI~\cite{xu2025dexumi} and
RwoR~\cite{heng2025rwor}.

\textbf{Target appearance bank.}
For parallel-jaw grippers, we construct a bank of
photographs of the target end-effector by sweeping
its jaw through its range of motion under the wrist
camera. Each photograph is indexed by its corresponding
metric jaw width.

\textbf{Source end-effector removal.}
We first remove the source end-effector from each
observation using the erasure pipeline described in
Appendix~\ref{app:erase}.

\textbf{Target end-effector compositing.}
For each observation, we select the target end-effector
photograph whose jaw width is nearest to the recorded
source jaw width. The selected photograph is composited
at its fixed position in the wrist-camera image.

\textbf{Human-to-dexterous-hand replacement.}
The human-hand experiment requires additional handling
of object occlusions, since human fingers may curl
behind a grasped object. In this setting, we track
the grasped object and composite it in front of the
replacement fingertips to produce a more realistic
representation of the grasp.

\subsection{Application During Training and Deployment}
\label{app:transformation_protocol}

For zero-shot transfer, hide and erase are applied
during both source policy training and target policy
deployment. Replace instead transforms the source
observations into the appearance of the target
end-effector before training, allowing deployment
on unmodified target observations.

For transfer with finetuning, the adaptation strategies
are applied only during pretraining. All policies
are subsequently finetuned on the same 25 unmodified
target demonstrations and deployed on unmodified
target observations. 
\end{document}